\documentclass[10pt,twocolumn,letterpaper]{article}

\usepackage{cvpr}

\usepackage{array}
\usepackage{colortbl}
\usepackage{multirow}
\usepackage{makecell}
\usepackage{xspace}
\usepackage{pifont}
\usepackage{microtype}
\usepackage{enumitem}
\newcommand{\hispace}{\mbox{HiSpace}\xspace}
\newcommand{\cmark}{\ding{51}}
\newcommand{\xmark}{\ding{55}}
\definecolor{famA}{HTML}{169FBE}
\definecolor{famB}{HTML}{DF7893}
\definecolor{famC}{HTML}{CE922D}
\definecolor{famD}{HTML}{8B77B8}
\definecolor{famE}{HTML}{35A78A}
\definecolor{ink}{HTML}{243447}

\newcommand{\numQA}{6,000}
\newcommand{\numHours}{23.3}
\newcommand{\numTypes}{16}
\newcommand{\numSources}{eleven}
\newcommand{\numModels}{33}

\definecolor{cvprblue}{rgb}{0.21,0.49,0.74}
\usepackage[pagebackref,breaklinks,colorlinks,allcolors=cvprblue]{hyperref}
\def\confName{CVPR}
\def\confYear{2027}
\makeatletter
\patchcmd{\@maketitle}{\vskip .375in}{\vskip .1in}{}{}
\patchcmd{\@maketitle}{\vspace*{24pt}}{\vspace*{6pt}}{}{}
\patchcmd{\@maketitle}{\vspace*{12pt}}{\vspace*{0pt}}{}{}
\makeatother
\title{Humans in Space: Benchmarking Dynamic Human-Grounded Spatial Reasoning}

\author{
Jiacheng Hua$^{\ast}$ \quad Yajing Gao$^{\ast}$ \quad Junqiao Wang \quad Jiaqi Hua \quad Haixin Cao 
\\ Zihan Xiao \quad Chi Zhang \quad Sen Cui \quad Miao Liu$^{\dagger}$ \\
College of AI, Tsinghua University\\
\tt\small \{hjc21,gyj24\}@mails.tsinghua.edu.cn \quad miaoliu@mail.tsinghua.edu.cn\\[-2pt]
\normalfont\small \url{https://hispace-bench.github.io}%
}

\begin{document}

\twocolumn[{%
\renewcommand\twocolumn[1][]{#1}%
\maketitle
\begin{center}
    \captionsetup{hypcap=false}
    \includegraphics[width=\textwidth]{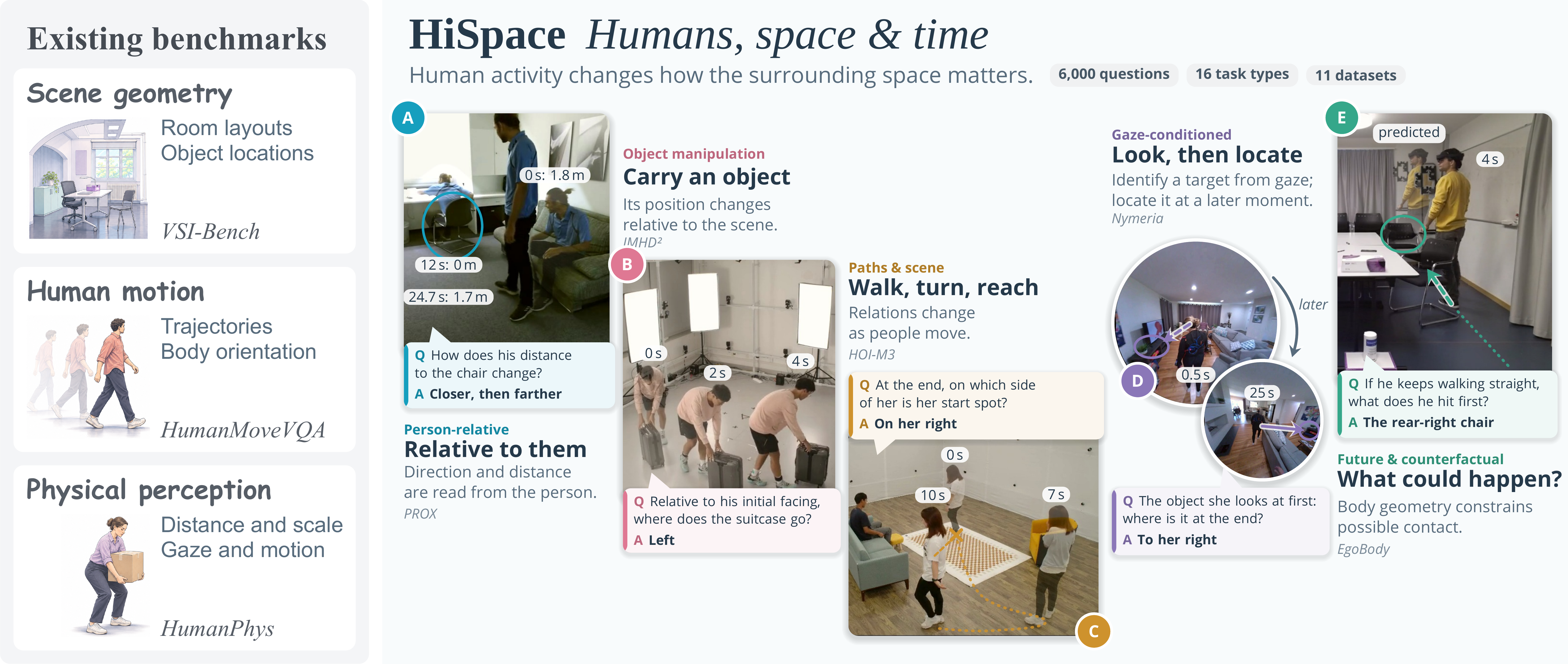}
    \captionof{figure}{\emph{Humans, space, and time.}
    While prior benchmarks on the left study scene geometry, human motion, or physical perception in isolation, \hispace couples human activity, space, and time in real exocentric video.
    Time-stamped composites and overlays illustrate our five task families: (A) person-relative direction and distance, (B) object manipulation in the person's initial frame, (C) paths and scene relations across turns, (D) gaze-conditioned target localization, and (E) future or counterfactual outcomes constrained by motion and body geometry.}
    \label{fig:teaser}
\end{center}
}]
\begingroup
\makeatletter
\def\@makefnmark{}
\long\def\@makefntext#1{\noindent #1}
\NoHyper
\footnotetext{%
    \makebox[1em][l]{$^\ast$}Equal contribution; listed in reverse alphabetical order by surname.\\
    \makebox[1em][l]{$^\dagger$}Corresponding author.
}
\endNoHyper
\makeatother
\endgroup

\begin{abstract}
People continually reshape the spatial meaning of a scene: walking and turning change what lies ahead, carrying changes where objects are, and a glance can single out an object to be found later.
Understanding real-world scenes therefore requires \emph{dynamic human-grounded spatial reasoning}: tracking how such behavior reorganizes spatial relations over time and constrains future outcomes.
We introduce \hispace (\emph{Humans in Space}), a benchmark of \numQA{} questions over \numHours{} hours of exocentric video from \numSources{} datasets.
Its \numTypes{} tasks span person-relative relations, object manipulation, paths, gaze, and future and counterfactual outcomes, with every answer computed from 3D human and scene annotations.
Across \numModels{} model configurations, the strongest scores 60.0 on a chance-normalized scale but only 26.4 when it must locate an object singled out by an earlier relation.
Controlled diagnostics locate the bottleneck in recovering human states from video rather than in reasoning over them: given annotated states as a text trace instead of the video, open models score 65 to 74 without thinking, against at most 41 from video even with thinking.
They recognize which way a person faces but not how the person turns, and asking for the same object displacement in the person's frame rather than the camera's consistently lowers accuracy.
Supervising these states in fine-tuning outperforms answer-only training and strengthens reliance on the video.
\hispace makes dynamic human-grounded spatial reasoning a measurable target for multimodal large language models.
\end{abstract}

\section{Introduction}
\label{sec:introduction}

\begin{flushright}
\small
\emph{``Why here rather than there, why now rather than then?''}\\
--- Blaise Pascal, \emph{Pens\'ees}
\end{flushright}

Echoing Blaise Pascal's insight, space and time are not merely physical coordinates but acquire meaning through human presence, behavior, and interaction.
As illustrated in \cref{fig:teaser}, the same object can be in front of a person, beside them, and behind them without moving itself.
As the person turns or walks through a room, their relation to the object shifts; when they pick it up and carry it elsewhere, its relation to the surrounding environment changes as well.
A brief look can also single out which object matters to a later spatial query after the person moves on, while ongoing motion and body geometry constrain what they can reach or collide with next.
Humans are therefore not merely moving entities within a 3D environment, but \emph{dynamic centers of spatial reference} and agents whose actions reshape relations among people, objects, and environments.

To interact seamlessly with the real world, an intelligent system must move beyond static scene geometry to understand how people perceive, navigate, and manipulate their surroundings.
Multimodal large language models (MLLMs) have made rapid progress in spatial reasoning and video understanding, yet their capacity for \emph{dynamic human-grounded spatial reasoning} remains unexplored.
We ask: \emph{to what extent can MLLMs understand the dynamic interplay between humans, space, and time?}

Existing benchmarks rarely test this coupling, as shown in \cref{fig:teaser} and \cref{tab:benchmark_comparison}.
Spatial video benchmarks study scene geometry, object dynamics, and situated awareness~\cite{yang2025thinking,li2025sti,zhang2025dsi,lin2025mmsivideo,li2026saw}, decoupling scene structure from human behavior, whereas human-centered benchmarks examine high-level events~\cite{cai2025humanvideo} or isolated trajectories, orientation, and physical quantities~\cite{gera2026humanmovevqa,zhang2026humanphys}.
We target the bridge between them: how movement, orientation, action, and gaze change a person's spatial relations to objects, other people, and the environment over time and shape future outcomes.

We introduce \hispace (\emph{Humans in Space}), \numQA{} questions over \numHours{} hours of real exocentric video from \numSources{} datasets with synchronized human motion and scene annotations.
Defined over 3D scene-state histories and illustrated in \cref{fig:overview}, its \numTypes{} tasks form five families: person-relative relations, object manipulation, paths and scene structure, gaze-conditioned relations, and future and counterfactual outcomes.
Following a \emph{compute-then-verbalize} pipeline, answers are computed from tracked people, objects, gaze, and scene geometry under strict margins before a language model phrases the questions; models receive only the video and the question, never the annotations.

Evaluating \numModels{} model configurations, we find that even the strongest leaves large headroom and falls furthest on tasks that resolve an earlier state in the person's current body frame, while scaling helps slowly and spatial specialists barely improve on their base.
We then analyze where this gap arises.
Replacing the video with structured traces of human states shows that recovering these states from video, rather than reasoning over them, is the main bottleneck.
Probing body orientation directly shows that models often recognize which way a person faces but not how they turn, and comparing questions that differ only in reference frame shows that adopting the person's frame adds a separate difficulty.
Controlled fine-tuning shows that camera-centric spatial training transfers little to these tasks, whereas supervising human states outperforms answer-only training.

In summary, our main contributions are threefold:
\begin{itemize}[leftmargin=*,topsep=2pt,itemsep=2pt]
    \item \hispace, a \numQA-question benchmark spanning \numTypes{} tasks across five families and \numSources{} real-video datasets, with every answer computed from 3D annotations.
    \item An evaluation of \numModels{} proprietary, open-weight, and spatial-specialist model configurations, revealing uneven performance across human-grounded spatial tasks, slow scaling, and limited specialist transfer.
    \item Controlled analyses through a shared human-state interface, HiState, that separate state recovery from reasoning and locate the main bottleneck in recovering dynamic human states from video, together with a state-supervision baseline that outperforms answer-only fine-tuning and relies more on visual evidence.
\end{itemize}

\section{Related Work}
\label{sec:related}
\begin{table}[t]
    \centering
    \let\hsiOriginalCheckmark\checkmark
    \let\hsiOriginalTimes\times
    
    \renewcommand{\checkmark}{%
        \textcolor{green!50!black}{\hsiOriginalCheckmark}%
    }
    \renewcommand{\times}{%
        \mathbin{\textcolor{red!80!black}{\hsiOriginalTimes}}%
    }
    \caption[Comparison with related benchmarks.]{
        \emph{Comparison with related benchmarks.}
        \# QA counts evaluation questions before augmentation.
        Exo.\ and Human denote third-person video and human-centric subjects or references; the remaining columns cover spatial relations, object manipulation, paths in scene structure, gaze or visibility, and future or counterfactual outcomes.
        $\checkmark$: explicit target;
        $\triangle$: partial or related;
        $\times$: not targeted.
        $^{*}$Camera-wearer reference; $^{\dagger}$four variants per question.
    }
    \label{tab:benchmark_comparison}
    \begingroup
    \scriptsize
    \setlength{\tabcolsep}{1.2pt}
    \renewcommand{\arraystretch}{1.05}
    \setlength{\aboverulesep}{0.4ex}
    \setlength{\belowrulesep}{0.65ex}
    \begin{tabular*}{\columnwidth}{@{\extracolsep{\fill}}lrccccccc@{}}
        \toprule
        \textbf{Benchmark}
        & \multicolumn{1}{c}{\textbf{\# QA}}
        & \textbf{Exo.}
        & \textbf{Human}
        & \textbf{Rel.}
        & \textbf{Manip.}
        & \textbf{Paths}
        & \textbf{Gaze}
        & \textbf{Future} \\
        \midrule
        VSI-Bench~\cite{yang2025thinking}
        & 5,130 & $\times$ & $\times$ & $\checkmark$ & $\times$
        & $\checkmark$ & $\times$ & $\times$ \\
        STI-Bench~\cite{li2025sti}
        & 2,064 & $\checkmark$ & $\times$ & $\checkmark$ & $\times$
        & $\triangle$ & $\times$ & $\times$ \\
        DSI-Bench$^{\dagger}$~\cite{zhang2025dsi}
        & 1,769 & $\checkmark$ & $\triangle$ & $\checkmark$ & $\times$
        & $\triangle$ & $\times$ & $\times$ \\
        MMSI-Video-Bench~\cite{lin2025mmsivideo}
        & 1,106 & $\checkmark$ & $\times$ & $\checkmark$ & $\checkmark$
        & $\checkmark$ & $\times$ & $\checkmark$ \\
        SAW-Bench$^{*}$~\cite{li2026saw}
        & 2,071 & $\times$ & $\checkmark$ & $\checkmark$ & $\triangle$
        & $\checkmark$ & $\times$ & $\triangle$ \\
        HumanVideo-MME~\cite{cai2025humanvideo}
        & 8,700 & $\checkmark$ & $\checkmark$ & $\times$ & $\times$
        & $\times$ & $\times$ & $\times$ \\
        HumanMoveVQA~\cite{gera2026humanmovevqa}
        & 10,203 & $\checkmark$ & $\checkmark$ & $\checkmark$ & $\times$
        & $\triangle$ & $\times$ & $\times$ \\
        HumanPhys~\cite{zhang2026humanphys}
        & 2,500 & $\checkmark$ & $\checkmark$ & $\checkmark$ & $\triangle$
        & $\triangle$ & $\checkmark$ & $\times$ \\
        \midrule
        \textbf{HiSpace (Ours)}
        & \textbf{6,000} & $\checkmark$ & $\checkmark$ & $\checkmark$ & $\checkmark$
        & $\checkmark$ & $\checkmark$ & $\checkmark$ \\
        \bottomrule
    \end{tabular*}
    \endgroup
\end{table}

\noindent\textbf{Spatial reasoning benchmarks.}
Video-based spatial reasoning benchmarks have progressively expanded from scene geometry to dynamic spatial understanding, as summarized in \cref{tab:benchmark_comparison}.
VSI-Bench~\cite{yang2025thinking} evaluates spatial layouts, relative relationships, and navigation from egocentric videos, while STI-Bench~\cite{li2025sti} and DSI-Bench~\cite{zhang2025dsi} extend the evaluation to motion-dependent spatial relations involving observers and objects.
More comprehensive benchmarks further explore spatial reasoning for interaction, planning, and situated awareness~\cite{lin2025mmsivideo,li2026saw}.
More closely related to our setting, SATE-Bench~\cite{guo2026sate} investigates human-centric spatial understanding from multiple exocentric viewpoints, emphasizing active viewpoint exploration to resolve occlusion and incomplete visual evidence.
These benchmarks primarily emphasize scene structure, observer--object dynamics, or viewpoint selection.
In contrast, \hispace centers spatial reasoning on humans observed in the scene, focusing on how human-grounded spatial relationships evolve with position and orientation over time.

\noindent\textbf{Human behavior understanding.}
Human behavior understanding has evolved from recognizing human actions to modeling interactions between people and their surrounding environments.
Action Genome~\cite{ji2020actiongenome} represents human activities through evolving human--object relationships, while Ego-Exo4D~\cite{grauman2024egoexo4d} provides fine-grained observations of human activities and interactions from synchronized first- and third-person views.
HumanMoveVQA~\cite{gera2026humanmovevqa} examines human trajectories and orientation changes in exocentric videos, and HumanPhys~\cite{zhang2026humanphys} investigates human physical perception, including motion, distance, and gaze.
Egocentric benchmarks also study how well models can infer a person's intent from first-person observations~\cite{peng2025eye,wang2026egointrospect}.
Taken together, these works characterize what people do, perceive, or intend.
\hispace asks how a person's movements, turns, and interactions reshape spatial relations with other people, objects, and scene structures over time.

\section{Benchmark Design}
\label{sec:design}
\begin{figure*}[t]
    \centering
    \includegraphics[width=\textwidth]{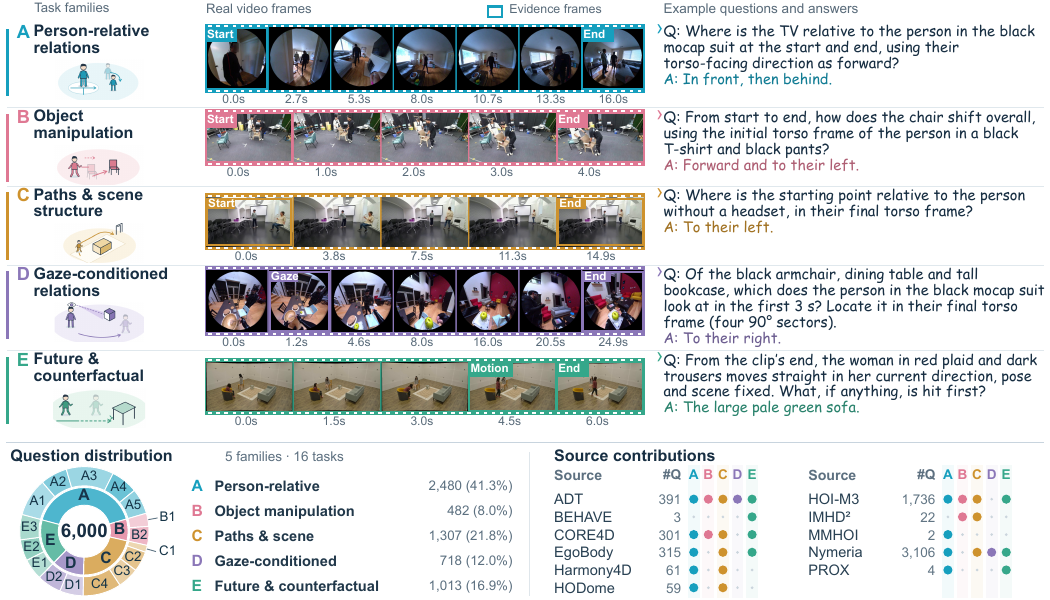}
    \caption{\emph{Task families and benchmark composition.}
    Each row is a real example; its question specifies the person, target, temporal anchors, and spatial reference, with outlined frames marking the temporal anchors.
    The inner and outer rings show question counts by family and task, while dots in the source table mark which families each dataset contributes to.}
    \label{fig:overview}
\end{figure*}

\hispace studies how 3D spatial relations evolve with human motion, gaze, and interaction in exocentric video.

\subsection{Problem Setting}
\label{sec:setting}

A model receives a video clip $V$ of an interval $[0,T]$, a question $q$, and options $\mathcal C$, and predicts an option $\hat y=f(V,q,\mathcal C)\in\mathcal C$.
Labels come from the annotated state history $\mathcal S=\{S(t)\}$ in world coordinates.
For each person $h$, $S(t)$ holds the position $\mathbf p_h(t)$, the body axes $\mathbf R_h(t)$ spanning right, forward, and up from the torso heading and the vertical, the body volume $B_h(t)$, and the gaze ray $\mathbf g_h(t)$; it also holds the camera pose and each object's pose and extent.

A question specifies a person $h$, target selector $\sigma$, temporal anchors $\tau$, reference $\mathcal F$, and relation $\rho$, with label
\begin{equation*}
y=Q_{\mathcal C}\bigl[\rho\bigl(\mathcal S;\,h,\sigma(\mathcal S),\tau,\mathcal F\bigr)\bigr],
\end{equation*}
where $Q_{\mathcal C}$ maps the computed outcome, such as a bearing, a distance trend, an encounter order, or whether a body-sized route is clear, to one of the options.
The selector can name an object or retrieve the target from the history: the object the person looked at, the landmark that was on their left, the place where a walk began.
A reference specifies an origin and axes in world coordinates, $\mathcal F(t)=(\mathbf o(t),\mathbf R(t))$, under which any world position $\mathbf x(t)$ is expressed as
\begin{equation*}
\mathbf x^{\mathcal F}(t)=\mathbf R(t)^\top\bigl(\mathbf x(t)-\mathbf o(t)\bigr).
\end{equation*}
The current-body reference $(\mathbf p_h(t),\mathbf R_h(t))$ moves and turns with the person.
The initial-body reference fixes it at an anchor $t_a$, so a displacement from $t_a$ to $t_b$ reads $\mathbf R_h(t_a)^\top(\mathbf x(t_b)-\mathbf x(t_a))$ however the person turns in between.
Anchoring $\mathcal F$ to the person's body, travel path, or viewpoint rather than to the external camera expresses spatial relations in the intrinsic coordinates of human behavior, invariant to camera placement and motion.

Two properties make these questions challenging.
The camera is placed and moves independently of the person, so directions in the image do not determine the answer, and $\mathbf R_h(t)$ must be recovered from how the person appears and moves.
And because the history can select the target, identifying what matters and evaluating its relation may happen at different moments, so the model must carry state across the clip.
Hypothetical questions add a stated motion from an observed state, such as walking straight ahead in a static scene, and $\rho$ evaluates its outcome using $B_h$.

\subsection{Task Taxonomy}
\label{sec:families}

The five families, illustrated in \cref{fig:overview}, group the \numTypes{} tasks by the human--scene dependency they test.
Some operations recur across families: remembered-target, start-point, and gazed-target direction (A2, C4, D2) all end by locating a target in the person's final frame, in eight $45^\circ$ sectors for A2 and C4 and four $90^\circ$ sectors for D2, but differ in whether an earlier spatial relation, a departed location, or a visual gaze event identifies the target.

\noindent\textbf{A. Person-relative relations.}
As the person walks or turns, a fixed object moves through their frame, from ahead to beside to behind.
Tasks follow a landmark's bearing across moments (A1), locate a target identified earlier by its relation to the person (A2), track how distance changes and when it is smallest (A3, A4), and test whether obstacles block the person's view of a target (A5).

\noindent\textbf{B. Object manipulation.}
Picking up and carrying an object moves it relative to the room, which recognizing the action alone does not resolve.
B1 follows the carried object's distance to a landmark; B2 asks for its net displacement in the person's initial frame, which stays fixed even if the person later turns and generally differs from the camera's view.

\noindent\textbf{C. Paths and scene structure.}
Two walks can share endpoints yet approach different landmarks or pass an obstacle on different sides.
Tasks ask the order in which landmarks are approached (C1), the sequence of turns (C2), the side on which an obstacle is passed (C3), and the direction back to the starting point from the final position and facing (C4), a place that no landmark need mark.

\noindent\textbf{D. Gaze-conditioned relations.}
A look can mark a moment (D1) or select an object (D2), so what matters is defined by where the person looked.
D1 measures the displacement between two looks in the body frame of the first; D2 locates an object looked at early in the clip relative to the person's final body position and torso orientation.

\noindent\textbf{E. Future and counterfactual outcomes.}
These tasks ask what will or would happen next, which body extent and motion constrain.
E1 asks what the person would hit first when walking straight from the final pose, E2 which object a reaching hand touches in the withheld continuation, and E3 whether a straight route to a target would be clear at the start and at the end of the clip.
A nearby object can lie outside the walking corridor while a more distant one blocks it, so position, pose, and obstacles must be considered together.

\begin{table*}[t]
\centering
\caption{\emph{Results on \hispace.}
Scores are chance-normalized (guessing 0, perfect 100); Avg is the unweighted mean over the \numTypes{} tasks, with 95\% bootstrap intervals of $\pm$1.5--1.8 overall and up to $\pm$11.6 per task, and the best score in each column is in bold.
Think marks models that reason before answering, and $^\dagger$GPT-6-Astra phrased the questions from ground-truth facts.}
\label{tab:results}
\begingroup
\fontsize{8}{9.3}\selectfont
\setlength{\tabcolsep}{1.4pt}
\renewcommand{\arraystretch}{1.18}
\newlength{\resultmodelwidth}
\newlength{\resulttaskwidth}
\settowidth{\resultmodelwidth}{Qwen2.5-VL-7B (base)}
\newlength{\resultthinkwidth}
\settowidth{\resultthinkwidth}{\textbf{Think}}
\setlength{\resulttaskwidth}{\dimexpr(\textwidth-\resultmodelwidth-\resultthinkwidth-25pt-36\tabcolsep)/16\relax}
\begin{tabular}{@{}p{\resultmodelwidth}>{\centering\arraybackslash}p{\resultthinkwidth}>{\centering\arraybackslash}p{25pt}*{16}{>{\centering\arraybackslash}p{\resulttaskwidth}}@{}}
\toprule
\multirow{2}{*}{\textbf{Model}} & \multirow{2}{*}{\textbf{Think}} & \cellcolor{ink!9}
& \multicolumn{5}{c}{\cellcolor{famA!18}\textbf{A: Person-relative}}
& \multicolumn{2}{c}{\cellcolor{famB!18}\textbf{B: Manip.}}
& \multicolumn{4}{c}{\cellcolor{famC!18}\textbf{C: Paths}}
& \multicolumn{2}{c}{\cellcolor{famD!18}\textbf{D: Gaze}}
& \multicolumn{3}{c@{}}{\cellcolor{famE!18}\textbf{E: Future}} \\
& & \cellcolor{ink!9}\multirow{-2}{*}{\textbf{Avg}} & \cellcolor{famA!9}\textbf{A1} & \cellcolor{famA!9}\textbf{A2} & \cellcolor{famA!9}\textbf{A3} & \cellcolor{famA!9}\textbf{A4} & \cellcolor{famA!9}\textbf{A5} & \cellcolor{famB!9}\textbf{B1} & \cellcolor{famB!9}\textbf{B2} & \cellcolor{famC!9}\textbf{C1} & \cellcolor{famC!9}\textbf{C2} & \cellcolor{famC!9}\textbf{C3} & \cellcolor{famC!9}\textbf{C4} & \cellcolor{famD!9}\textbf{D1} & \cellcolor{famD!9}\textbf{D2} & \cellcolor{famE!9}\textbf{E1} & \cellcolor{famE!9}\textbf{E2} & \cellcolor{famE!9}\textbf{E3} \\
\midrule
\multicolumn{19}{@{}l}{\textit{Proprietary models}} \\
\addlinespace[1pt]
Gemini-4-Argon & \cmark & \textbf{60.0} & \textbf{92.3} & \textbf{26.4} & \textbf{70.1} & \textbf{63.5} & \textbf{62.9} & 59.4 & 77.1 & \textbf{74.4} & 79.5 & \textbf{98.8} & \textbf{30.8} & \textbf{42.6} & 43.7 & 57.2 & 32.3 & \textbf{49.2} \\
GPT-6-Astra$^\dagger$ & \cmark & 57.2 & 78.0 & 19.4 & 62.2 & 54.0 & 52.4 & 61.4 & 77.1 & 60.8 & \textbf{80.0} & 95.9 & 29.0 & 33.5 & 44.8 & \textbf{59.3} & \textbf{57.9} & \textbf{49.2} \\
GPT-6.1-Sol & \cmark & 56.2 & 75.9 & 21.4 & 62.4 & 56.0 & 50.7 & \textbf{62.1} & \textbf{78.5} & 60.6 & 71.2 & 90.9 & 28.6 & 35.0 & \textbf{48.5} & \textbf{59.3} & 49.1 & \textbf{49.2} \\
\midrule
\multicolumn{19}{@{}l}{\textit{Open-weight models}} \\
\addlinespace[1pt]
Qwen3.8-Flash-Next & \cmark & 42.4 & 60.4 & 14.0 & 62.6 & 56.6 & 40.6 & 54.0 & 58.8 & 53.7 & 55.6 & 87.6 & 12.6 & 24.8 & 13.8 & 27.0 & 18.8 & 36.9 \\
Qwen3.8-27B & \cmark & 38.0 & 59.4 & 14.8 & 56.8 & 46.1 & 37.5 & 52.0 & 59.3 & 45.6 & 46.0 & 79.3 & 9.6 & 16.9 & 17.1 & 20.8 & 12.1 & 34.4 \\
Qwen3.5-397B & \cmark & 29.6 & 36.2 & 7.5 & 42.5 & 53.7 & 29.5 & 39.8 & 44.8 & 43.1 & 25.1 & 31.7 & 9.2 & 13.1 & 13.4 & 39.6 & 12.1 & 31.6 \\
Gemma-4-31B & \cmark & 17.6 & 26.0 & 4.4 & 28.8 & 32.4 & 16.0 & 26.2 & 23.7 & 31.8 & 8.5 & 6.4 & 2.2 & 4.8 & 6.5 & 26.2 & 7.5 & 30.9 \\
InternVL3.5-241B & \cmark & 11.9 & 17.7 & 3.8 & 17.6 & 24.8 & 17.7 & 19.5 & 1.3 & 21.1 & 4.1 & 6.0 & $-$0.6 & 4.4 & 7.6 & 13.2 & 13.3 & 18.9 \\
Qwen3-VL-32B & \xmark & 9.6 & 4.5 & 2.1 & 10.6 & 31.7 & 0.3 & 19.5 & 1.8 & 34.0 & 0.7 & 5.6 & $-$1.4 & 2.9 & 1.0 & 18.2 & 15.5 & 7.2 \\
MiMo-VL-7B-RL & \cmark & 7.0 & $-$0.4 & 4.1 & 19.2 & 26.4 & 5.2 & 19.5 & 3.2 & 24.6 & 0.2 & 3.5 & $-$2.2 & 0.7 & 2.5 & $-$8.6 & 9.6 & 3.7 \\
\midrule
\multicolumn{19}{@{}l}{\textit{Spatial and video reasoning models}} \\
\addlinespace[1pt]
Qwen2.5-VL-7B (base) & \xmark & 2.5 & 4.0 & 5.0 & 2.4 & 3.8 & 1.4 & $-$0.2 & 1.3 & 10.9 & $-$3.3 & 3.1 & $-$2.0 & 2.9 & $-$7.4 & 9.4 & 7.5 & 1.2 \\
VST-7B-RL & \cmark & 5.2 & 5.6 & 2.4 & 3.8 & 10.7 & 3.1 & $-$0.2 & 5.5 & 21.3 & 1.5 & 3.1 & 1.8 & $-$0.5 & $-$7.4 & 22.9 & 3.7 & 5.8 \\
SpaceR & \cmark & 4.7 & 10.3 & 0.7 & 0.9 & 4.1 & 1.0 & 3.9 & 3.6 & 13.1 & 0.2 & 4.8 & 5.6 & $-$5.8 & 6.8 & 18.2 & 3.7 & 4.1 \\
Video-R1-7B & \cmark & 2.6 & 4.9 & 3.8 & 5.0 & 5.4 & 0.0 & $-$3.5 & 6.9 & 1.5 & $-$4.6 & 0.6 & $-$1.0 & 2.5 & 3.6 & 12.4 & 4.9 & $-$0.2 \\
\bottomrule
\end{tabular}
\par\vspace{3pt}
\begin{minipage}{\textwidth}
\fontsize{8}{9.3}\selectfont
\textbf{Tasks:} A1 relative-direction change; A2 remembered-target direction; A3 distance trend; A4 closest moment; A5 person-view visibility;
B1 object--landmark distance; B2 object displacement direction;
C1 approach order; C2 turn sequence; C3 passing side; C4 start-point direction;
D1 gaze-delimited movement; D2 gaze-selected target direction;
E1 first collision under straight motion; E2 next hand contact; E3 straight-path clearance.
\end{minipage}
\endgroup
\end{table*}

\subsection{Data and Construction}
\label{sec:data}

\hispace contains \numQA{} questions on 6,000 distinct clips, totaling \numHours{} hours; clips have a median duration of 15\,s, and 58.3\% use a moving camera.
The \numSources{} sources span Aria Digital Twin and Nymeria/NymeriaPlus~\cite{pan2023adt,ma2024nymeria,detone2026nymeriaplus}; the human--object interaction datasets HOI-M3, CORE4D, HODome, IMHD$^2$, BEHAVE, and MMHOI~\cite{zhang2024hoim3,liu2025core4d,zhang2023neuraldome,zhao2024imhoi,bhatnagar2022behave,kogashi2026mmhoi}; and human motion in EgoBody, Harmony4D, and PROX~\cite{zhang2022egobody,khirodkar2024harmony4d,hassan2019prox}.
They contribute complementary evidence, namely tracked objects, eye gaze, body meshes, and fixed and moving cameras, so the mixture varies by task: CORE4D supplies 86.3\% of the net-displacement questions and Nymeria 97.1\% of the gaze-conditioned ones, while Nymeria and HOI-M3 together contribute 80.7\% overall.

\noindent\textbf{From captures to events.}
Per-source adapters align each recording's tracks into one timeline of person position and body orientation, object pose and extent, eye gaze, camera pose, and scene geometry.
From this timeline we derive events such as approaching a landmark, passing an obstacle, looking at a target, and making hand contact, which supply the temporal anchors of the questions.

\noindent\textbf{Compute, then verbalize.}
For each task we search candidate people, targets, and intervals and compute the answer before any text is written.
Next-contact labels come from the recorded continuation, which the input video never shows, and hypothetical motions are tested against the scene with body meshes or width-aware approximations, according to the source.
Labels clear fixed geometric margins---keeping direction labels away from sector boundaries across their window---so bearings, distances, and clearances do not hinge on annotation noise.
A language model (GPT-6-Astra) then phrases the question and options from these facts without changing the selected person, target, reference, or anchors.
The wording preserves indirect target selection---listing candidates and singling one out only by an initial relation or look---and disambiguates similar objects by visual attributes within their semantic class.

\noindent\textbf{Answer reliability and checks.}
We verify answerability across all \numQA{} questions against the video input models actually receive: all visual evidence required to determine each answer is available under 2\,FPS sampling, and gaze-conditioned targets yield consistent judgments from face orientation and eye gaze, ensuring that ground-truth labels remain reliable under the evaluation protocol.
Every option set holds distinct values with the computed answer exactly once.
Qwen3.8-27B also answered every construction batch, with and without the video, to expose shortcuts and overly easy task designs, while no question was kept or removed by whether it answered correctly; on the final benchmark, it scores 0.5 without the video, close to chance.
Each question retains its video segment and the annotation facts determining its answer, so every label remains auditable.

\section{Experiments}
\label{sec:evaluation}
\subsection{Evaluation Setup}
\label{sec:eval_setup}

\noindent\textbf{Models and protocol.}
We evaluate \numModels{} model configurations on all \numQA{} questions: the proprietary Gemini-4-Argon, GPT-6-Astra, and GPT-6.1-Sol at high reasoning effort; open-weight models from the Qwen, Gemma, InternVL, and MiMo families; and the spatial and video reasoning models VST~\cite{yang2025vst}, SpaceR~\cite{ouyang2025spacer}, and Video-R1~\cite{feng2025videor1} together with their shared base, Qwen2.5-VL-7B~\cite{bai2025qwen25vl}.
\Cref{tab:results} reports 14 representative configurations spanning these groups.
Every model observes clips at 2\,FPS under its recommended settings; thinking models reason step by step within a 16,384-token budget before answering, whereas non-thinking models predict the option letter directly.

\noindent\textbf{Chance-normalized score.}
Questions have four, six, or eight options, so their chance rates differ.
Over any evaluation question set $\mathcal Q$, we compute
\begin{equation*}
\mathrm{score}(\mathcal Q)=\frac{100}{|\mathcal Q|}\sum_{i\in\mathcal Q}
\frac{\mathbf{1}[\hat y_i=y_i]-1/K_i}{1-1/K_i},
\end{equation*}
where $K_i$ is the number of options of question $i$ and invalid outputs count as wrong.
Uniform guessing scores 0 and a perfect model 100, and the overall score is the unweighted mean of the \numTypes{} task scores, so large tasks do not dominate it.
All results below report this chance-normalized score unless explicitly noted as raw or balanced accuracy.

\subsection{Main Results}
\label{sec:eval_basic}

As \cref{tab:results} shows, even frontier proprietary models leave substantial headroom: Gemini-4-Argon leads at 60.0, followed by GPT-6-Astra (57.2) and GPT-6.1-Sol (56.2), while the strongest open-weight models, Qwen3.8-Flash-Next (42.4) and Qwen3.8-27B (38.0), trail by nearly twenty points, particularly on gaze-conditioned queries (D1--D2) and embodied future outcomes (E1--E3).
Yet the sharpest divide runs across task structure rather than model family.
Leading models handle locally observable motion well---exceeding 90 on passing side (C3) and 75 on direction change (A1) and object displacement (B2)---but drop sharply whenever an earlier spatial anchor must be resolved in the person's \emph{final} body frame after intermediate movement and rotation: Gemini falls to 26.4 on remembered-target direction (A2) and 30.8 on start-point direction (C4), and open models score at most 14.8.
Both tasks rank among the three hardest for every capable model, and they stay hard for the proprietary models even with double the thinking budget, a relaxed $45^\circ$ tolerance, or fixed cameras only, so the difficulty lies in resolving the earlier anchor in the final body frame, not in fine sector boundaries or camera motion.

\begin{figure}[t]
    \centering
    \includegraphics[width=\columnwidth]{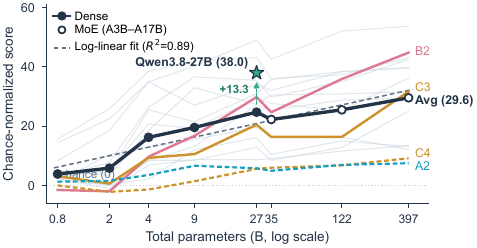}
    \caption{\emph{Scaling within Qwen3.5.} Chance-normalized scores from 0.8B to 397B total parameters on a logarithmic axis, with individual tasks in gray and representative tasks plus the 16-task mean highlighted. Open markers indicate MoE models (3B, 10B, and 17B active), the dashed line shows the log-linear fit ($R^2=0.89$), and the star marks Qwen3.8-27B.}
    \label{fig:scaling}
\end{figure}

\Cref{fig:scaling} shows that scaling within Qwen3.5 from 0.8B to 397B parameters reinforces this divide.
Overall scores grow log-linearly at $+9.6$ points per tenfold parameter increase ($R^2=0.89$).
Active parameters govern sparse variants, as Qwen3.5-35B-A3B, which activates 3B, trails the dense 27B by 2.5 points, and generational improvements outweigh raw scale, as Qwen3.8-27B at 38.0 surpasses the 15-times-larger Qwen3.5-397B at 29.6.
However, scaling gains accrue mainly to local motion tasks, whereas remembered-target and start-point direction stay below 10 across 0.8B--397B: scaling a general-purpose backbone does not induce cross-time tracking in an observed person's frame.

\subsection{Specialists and Cross-Benchmark Transfer}
\label{sec:analysis_transfer}

\noindent\textbf{Spatial and video reasoning models.}
VST, SpaceR, and Video-R1 are all fine-tuned from Qwen2.5-VL-7B for spatial or video reasoning, yet in \cref{tab:results} they score only 2.6--5.2, barely above the base model at 2.5.
On remembered-target direction, all three fall below the base, at 0.7--3.8 versus 5.0.

\noindent\textbf{Cross-benchmark transfer.}
We fine-tune Qwen3-VL-8B and Qwen3.5-9B in both directions between \hispace and four external spatial benchmarks, VSI-Bench~\cite{yang2025thinking}, STI-Bench~\cite{li2025sti}, ViewSpatial-Bench~\cite{li2025viewspatial}, and MMSI-Bench~\cite{yang2025mmsibench}, using LoRA under identical settings and each benchmark's official evaluation protocol.
Training on the external benchmarks, individually or pooled, brings no reliable gain on \hispace: pooled training changes raw accuracy by $-1.6$ and $+0.4$ percentage points, whereas in-domain \hispace training adds 9.5 and 18.7, suggesting that static-layout and camera-centric training covers little of dynamic human-frame reasoning.
Conversely, \hispace training improves Qwen3.5-9B by 2.9 points on VSI-Bench and 5.4 points on ViewSpatial-Bench, exceeding by 2.2 and 4.1 points a control that trains on the same questions with mismatched videos to isolate answer-format adaptation.
The ViewSpatial gain concentrates in its \emph{person-perspective} categories, at 5.9--10.5 points versus 1.4--2.9 for camera perspective; on Qwen3-VL-8B, by contrast, the gains only match the mismatched-video control.

\subsection{Decomposition Analysis}
\label{sec:analysis}

\begin{figure}[t]
    \centering
    \includegraphics[width=\columnwidth]{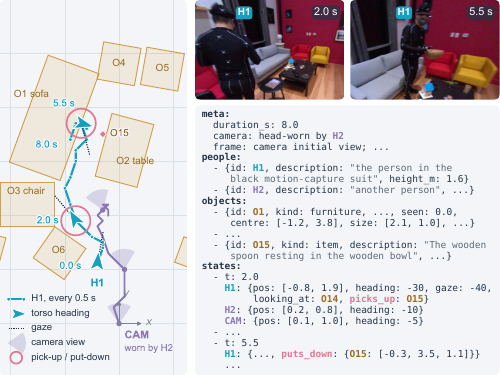}
    \caption{\emph{Annotated HiState} of an ADT clip from a head-worn camera.
    Right: frames at 2.0 and 5.5\,s and an excerpt of the record's four sections.
    Left: the same record drawn top-down in the camera's initial frame (1\,m grid) with the excerpt's IDs: H1's path, torso heading, and gaze, the path and views of the camera worn by H2, object footprints, and the spoon O15 picked up at 2.0\,s and put down at 5.5\,s.
    Each entity has one color throughout.}
    \label{fig:histate}
\end{figure}

\begin{figure}[t]
    \centering
    \includegraphics[width=\columnwidth]{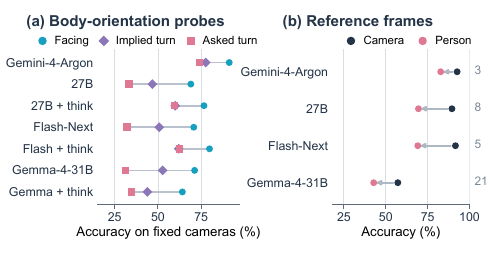}
    \caption{\emph{Turns and reference frames.}
    (a) Accuracy on the 205 fixed-camera probe clips for start and end facing, the net turn implied by a model's own two facing answers, and the turn asked directly; the dashed line marks chance.
    (b) Accuracy on the 285 paired object-displacement questions in the camera's frame and in the person's initial frame; numbers at right give the percentage of camera-frame answers when the two frames disagree.}
    \label{fig:turns_frames}
    \label{fig:human_dynamics}
    \label{fig:human_frame}
\end{figure}

We next examine where the errors arise on a 1,600-question subset with 100 questions per task. As summarized in \cref{fig:analysis,fig:turns_frames}, we replace the video with annotated or predicted human states, probe body orientation directly, and compare paired questions that differ only in reference frame.

\phantomsection\label{sec:analysis_state}
\phantomsection\label{sec:analysis_reasoning}
\noindent\textbf{State recovery versus reasoning.}
Following the descriptor--reasoner view of TRACE~\cite{hua2026trace}, we factorize prediction on input $X=(V,q,\mathcal C)$ through a record $\mathcal H$ of the scene-state history $\mathcal S$ defined in \cref{sec:setting}:
\begin{equation*}
(\hat y,\hat{\mathcal H})=\arg\max_{y,\mathcal H}
\underbrace{p_\theta(y\mid\mathcal H,X)}_{\text{reasoning}}\,
\underbrace{p_\theta(\mathcal H\mid X)}_{\text{state recovery}}.
\end{equation*}
To intervene on $\mathcal H$ across models without leaking question-specific cues, we instantiate it as \emph{HiState} (\cref{fig:histate}), a structured text record in the camera's initial frame with four sections:
\texttt{meta} gives the duration, camera mode, and coordinate convention;
\texttt{people} describes each person's appearance and height;
\texttt{objects} registers extents and first-seen poses;
and \texttt{states} lists every 0.5\,s each person's floor position $\mathbf p_h$ and torso heading, which fixes $\mathbf R_h$, pick-ups and put-downs, the gaze and gaze target of H1 where available, and the camera pose.
HiState thus covers $\mathcal S$ except the body volume $B_h$ and the gaze of other people.
We compare the \emph{annotated} HiState $\mathcal H^\star$, rendered from 3D annotations, with a \emph{predicted} HiState $\hat{\mathcal H}\sim p_{\theta_{\mathrm w}}(\mathcal H\mid V)$ that a writer $\theta_{\mathrm w}$ produces from the video without seeing $(q,\mathcal C)$, and let a reasoner $\theta_{\mathrm r}$ evaluate the reasoning term $p_{\theta_{\mathrm r}}(y\mid\mathcal H,q,\mathcal C)$ at $\mathcal H^\star$ or $\hat{\mathcal H}$ without the video, so that their gap isolates state recovery. This decomposition yields three main findings:

\begin{figure}[t]
    \centering
    \includegraphics[width=\columnwidth]{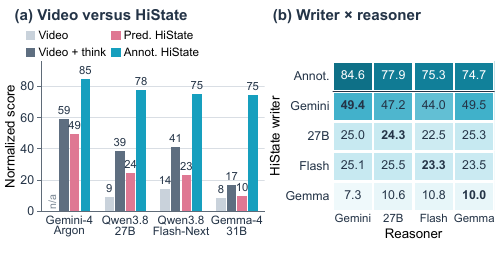}
    \caption{\emph{State recovery versus reasoning} on the 1,600-question analysis subset.
    (a) Normalized scores from raw video without and with thinking, and with thinking from each model's own predicted HiState $\hat{\mathcal H}$ and from the annotated HiState $\mathcal H^\star$; Gemini-4-Argon always thinks.
    (b) Cross-model reasoning over $\mathcal H^\star$ and each model's $\hat{\mathcal H}$: scores follow the state writer rather than the reasoner.}
    \label{fig:analysis}
    \label{fig:records}
\end{figure}

\begin{itemize}[leftmargin=*]
    \item \textbf{State recovery is the bottleneck.}
    As \cref{fig:analysis}a shows, replacing the video with $\mathcal H^\star$ lifts non-thinking scores from 8.3--14.3 to 64.9--73.8 for Qwen3.8-27B, Flash-Next, and Gemma-4-31B, far above thinking over video at 17.1--41.3. Thinking on top of $\mathcal H^\star$ adds only 1.6--9.8 points, reaching 74.7--77.9.
    Gemini-4-Argon, which always thinks, rises from 58.9 on video to 84.6 on $\mathcal H^\star$.
    Conversely, reasoning over each model's own $\hat{\mathcal H}$ falls below thinking on video, to 10.0--24.3 for the open models and 49.4 for Gemini-4-Argon.
    Swapping writers and reasoners in \cref{fig:analysis}b shows that \emph{performance follows the state writer rather than the reasoner}: all four reasoners score 74.7--84.6 on $\mathcal H^\star$, 44.0--49.5 on Gemini-4-Argon's trace, 22.5--25.5 on either Qwen3.8 trace, and 7.3--10.8 on Gemma-4-31B's.
    Notably, reasoning over Gemini-4-Argon's state record lifts every open-weight model above its own video-thinking score and nearly triples Gemma-4-31B's score, from 17.1 on video to 49.5.

    \item \textbf{Position and orientation errors dominate.}
    To locate the errors in $\hat{\mathcal H}$, we align Qwen3.8-27B's own $\hat{\mathcal H}$ and $\mathcal H^\star$ to the annotated timeline, after which the 27B with thinking scores 24.9 and 76.3 on them, and swap four field groups between the two: the layout (\texttt{meta} and \texttt{objects}), the positions of people and the camera with people's heights, their orientations (headings and gaze), and events (gaze targets and object handling).
    Annotated positions and orientations lift $\hat{\mathcal H}$ to 30.1 and 35.1 alone and to 49.7 together, whereas annotated events leave it at 24.0.
    The annotated layout pays off together with annotated positions, adding 12.2 points on top of them, but alone lowers the score to 17.2, where it conflicts with the predicted positions.
    Conversely, replacing one group of $\mathcal H^\star$ with that of $\hat{\mathcal H}$ costs 41.3 points for positions, 30.2 for orientations, 22.3 for the layout, and 5.5 for events.

    \item \textbf{Evidence, not computation, limits the rest.}
    Residual errors under $\mathcal H^\star$ concentrate in future and counterfactual tasks, which score 44.0--49.8 against 73.4--97.3 for the other four families and depend on the omitted body volume $B_h$ and contact geometry.
    Given explicit coordinates in text, open models solve coordinate transformations with over 98\% accuracy.
    On raw video, by contrast, neither multi-sample voting, which adds 2.5 points for Qwen3.8-27B, nor structured spatial prompting closes the gap, and shuffling the frames erases 60--91\% of thinking's gain, suggesting that thinking helps mainly by extracting temporal evidence from the video itself.
\end{itemize}

\phantomsection\label{sec:analysis_composition}
\noindent\textbf{Isolating human states.}
To see which human states fail, we directly ask models about a person's facing, net turn, and change in distance on the subset's clips.
Without thinking, the open models identify start or end camera-relative facing and distance change well above chance (60--67\% and 60--68\% balanced accuracy), yet reach only 33--35\% on net body turn (25\% chance) and at most 9.4\% on quarter turns.
Under a fixed camera, the net turn follows from the initial and final facing, and \cref{fig:turns_frames}a shows that composing each model's own two facing answers recovers the turn better than asking for it directly (47--53\% versus 31--33\% raw accuracy, $p<0.003$).
Thinking closes this composition gap for both Qwen3.8 models, which reach about 60\%, but not for Gemma-4-31B (43.9\% composed versus 34.6\% asked, $p=0.02$).
Gemini-4-Argon identifies facing in 91.2\% of cases and reaches 77.6\% composed versus 74.1\% asked.

Even without turning, expressing motion in another person's body frame rather than the camera's is error-prone.
\Cref{fig:turns_frames}b compares paired object-displacement questions that share the same clip and motion: switching from the camera's frame to the person's initial frame lowers raw accuracy by 14.4--22.5 percentage points for the open models and by 9.8 points even for Gemini-4-Argon ($p<0.01$ each).
Where the two frames disagree, Gemma-4-31B gives the camera-frame answer in 21.3\% of cases, versus 3.3--8.2\% for the other models, consistent with the limited transfer from camera-centric benchmarks in \cref{sec:analysis_transfer}.

Finally, adding the queried person's ground-truth positions and headings to the video lifts thinking scores from 38.7 to 57.1 for Qwen3.8-27B and from 41.3 to 61.3 for Flash-Next, and adding all people's trajectories reaches 65.1 and 66.2.
The gain concentrates on moving-camera clips (Nymeria and ADT), where video alone scores only 23.9 and 27.4 and the queried person's states more than double both scores, against gains of 6.0 and 8.5 points under fixed cameras.
Monocular 3D human estimates from GVHMR~\cite{shen2024gvhmr} instead yield 36.2 and 37.1, below video alone, indicating that current off-the-shelf estimates are not yet accurate enough to stand in for annotated human states.
Likewise, adding its own $\hat{\mathcal H}$ to the video lowers the 27B's score to 28.9, whereas the same record with annotated positions and orientations raises it to 59.0, and $\mathcal H^\star$ to 85.2.

\subsection{State Supervision}
\label{sec:analysis_enhancement}

\begin{table}[t]
\centering
\caption{\emph{Effect of state supervision.} Chance-normalized macro-averaged scores of Qwen3.5-4B on the 1,200 test questions of a recording-disjoint 80:20 train--test split. Fine-tuned models are trained for two epochs. Boldface indicates the better-performing fine-tuning strategy in each column, and gray numbers give the gain over answer-only fine-tuning.}
\label{tab:state-supervision}
\begingroup
\fontsize{8}{9.3}\selectfont
\setlength{\tabcolsep}{4pt}
\setlength{\aboverulesep}{0pt}
\setlength{\belowrulesep}{0pt}
\renewcommand{\arraystretch}{1.32}
\newlength{\supcolwidth}
\setlength{\supcolwidth}{0.26\columnwidth}
\begin{tabular}{p{\dimexpr\columnwidth-2\supcolwidth-6\tabcolsep\relax}>{\centering\arraybackslash}p{\supcolwidth}>{\centering\arraybackslash}p{\supcolwidth}}
\toprule
\textbf{Fine-tuning} & \textbf{Thinking} & \textbf{Non-thinking} \\
\midrule
No fine-tuning & 18.1 & \phantom{0}3.6 \\
Answer-only & 21.2 & 22.5 \\
\rowcolor{ink!5}State-supervised & \textbf{22.1}\rlap{\,\scriptsize\textcolor{ink!55}{+0.9}} & \textbf{27.1}\rlap{\,\scriptsize\textcolor{ink!55}{+4.6}} \\
\bottomrule
\end{tabular}
\endgroup
\end{table}

Since recovering human states from video is the main bottleneck, supervising only final option labels offers an indirect learning signal that need not ground intermediate spatial states.
Besides the answer loss of \emph{answer-only} fine-tuning, \emph{state-supervised} fine-tuning adds auxiliary targets over verified person-relative bearings, distances, turns, and displacements, $\mathcal L=\mathcal L_{\mathrm{QA}}+\mathcal L_{\mathrm{state}}$; these targets are used only in training, and no state is given at inference.
We fine-tune Qwen3.5-4B with LoRA and a frozen vision encoder under identical settings on a recording-disjoint 80:20 split of all \numQA{} questions for two epochs.
As \cref{tab:state-supervision} shows, state supervision improves over answer-only fine-tuning in both inference modes, with a substantially larger gain in non-thinking mode (27.1 versus 22.5, +4.6) than in thinking mode (22.1 versus 21.2, +0.9).
Without thinking, the state-supervised model also scores 9.0 points above the base model with thinking.
With thinking, it leaves only 0.1\% of its reasoning blocks unclosed, against 26\% after answer-only training.

Ablations on a three-seed replication with a different data split indicate that the gains come from grounded spatial supervision rather than extra training text: state targets from mismatched recordings lower raw thinking accuracy by 5.3 percentage points, and omitting, mismatching, or shuffling the test video reduces raw accuracy by 3.0--3.6 percentage points more under state supervision than under answer-only fine-tuning.
Direct state probes without thinking localize the improvement to person-centric distance estimation, where state supervision reaches 46.5--49.3\% balanced accuracy versus 30.9--44.8\% for the base and answer-only models, whereas fine-grained bearing accuracy stays near chance.
Together with the turn probes of \cref{sec:analysis}, this marks orientation as the human state hardest to recover from video.

\section{Conclusion}
\label{sec:conclusion}

\hispace measures how well multimodal models understand the dynamic interplay among human activity, space, and time.
The strongest model reaches 60.0 on a chance-normalized scale, and every model above 15 scores among its lowest where an earlier spatial anchor must be related to the person's final position and facing.
Spatial post-training and fine-tuning on existing spatial benchmarks bring little gain on \hispace, suggesting that such training covers little of dynamic human-frame reasoning.
Controlled interventions identify visual state recovery and person-relative reasoning as major difficulties: open-weight models benefit substantially from reliable state records, yet struggle to write such records themselves, track body turns, or anchor displacements to an observed person's torso from video.
Guided by these findings, auxiliary supervision with verified spatial states improves video question answering beyond answer-only fine-tuning and strengthens reliance on visual evidence, with the clearest state-level gains in distance estimation.
By pairing every question with auditable 3D state histories and diagnostic controls, \hispace provides a principled testbed for models that represent people as dynamic frames of reference and embodied physical agents.
\par
{
    \small
    \bibliographystyle{ieeenat_fullname}
    \bibliography{refs}
}

\end{document}